# REASSESSING THE VALUE OF EXPLAINABLE AI (XAI) IN MEDICINE: CURRENT AND FUTURE PERSPECTIVE

Hugues Turbé [1,2*], Mina Bjelogrlic[1,2], Peter L. Elkin[3,4], Gianmarco Mengaldo[5,6], Wojciech Samek[7,8,9], Christian Lovis[1,2]

[1] Division of Medical Information Sciences, Geneva University Hospitals, Geneva, Switzerland.

[2] Department of Radiology and Medical Informatics, University of Geneva, Geneva, Switzerland.

[3] Department of Biomedical Informatics, Jacobs School of Medicine and Biomedical Sciences, University at Buffalo, Buffalo, New York, USA.

[4] U.S. Department of Veterans Affairs, Office of Clinical Informatics, Washington, District of Columbia, United States, USA.

[5] Department of Mechanical Engineering, National University of Singapore, Singapore, Singapore.

[6] Department of Mathematics, National University of Singapore, Singapore, Singapore.

[7] Department of Artificial Intelligence, Fraunhofer Heinrich Hertz Institute, Berlin, Germany.

[8] Department of Electrical Engineering and Computer Science, Technische Universität, Berlin, Germany.

[9] BIFOLD – Berlin Institute for the Foundations of Learning and Data, Berlin, Germany.

## Abstract

The rapid integration of artificial intelligence (AI) into healthcare has intensified debate over the role of explainable AI (XAI). In this Perspective, we connect the technical capabilities and validation requirements of XAI methods with the clinical and socio-technical contexts in which explanations are interpreted and used. This integrative view frames XAI utility as inherently context-dependent and examines how XAI may contribute to clinical safety, human-centered and calibrated AI adoption, and scientific understanding in medicine.

[*] Corresponding author: Hugues.turbe@unige.ch

# Introduction

In recent years, artificial intelligence (AI) has been increasingly integrated into healthcare applications, driving significant advancements in diagnostics, patient management, and clinician support [1]. However, the internal representations and decision processes of many contemporary AI systems, particularly those based on deep neural networks, often remain hidden from users and even developers [2]. This “black box” nature has fostered the field of explainable artificial intelligence (XAI), which looks at uncovering, at least partially, the concepts or decision processes governing these systems. Research in XAI has produced a diverse set of techniques with direct medical relevance across text, image, and tabular modalities as illustrated in Figure 1.

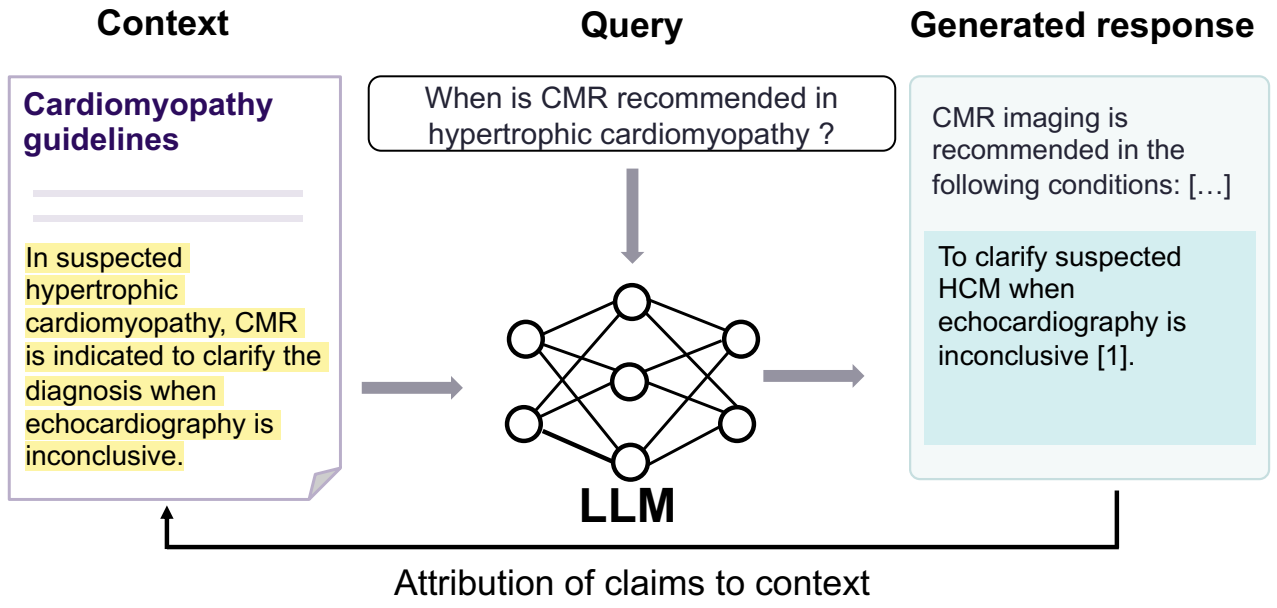

*(a) Source grounding*

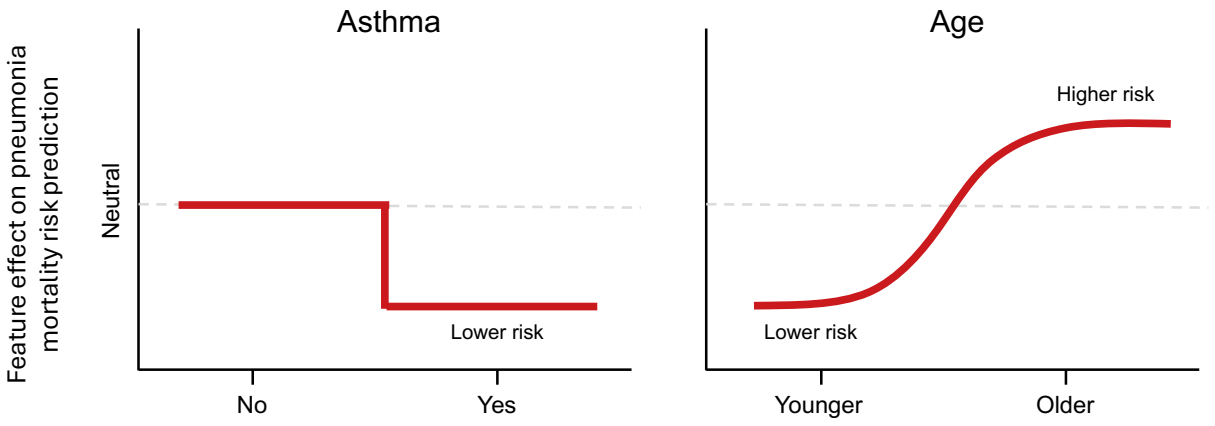

*(b) Feature-based explanation*

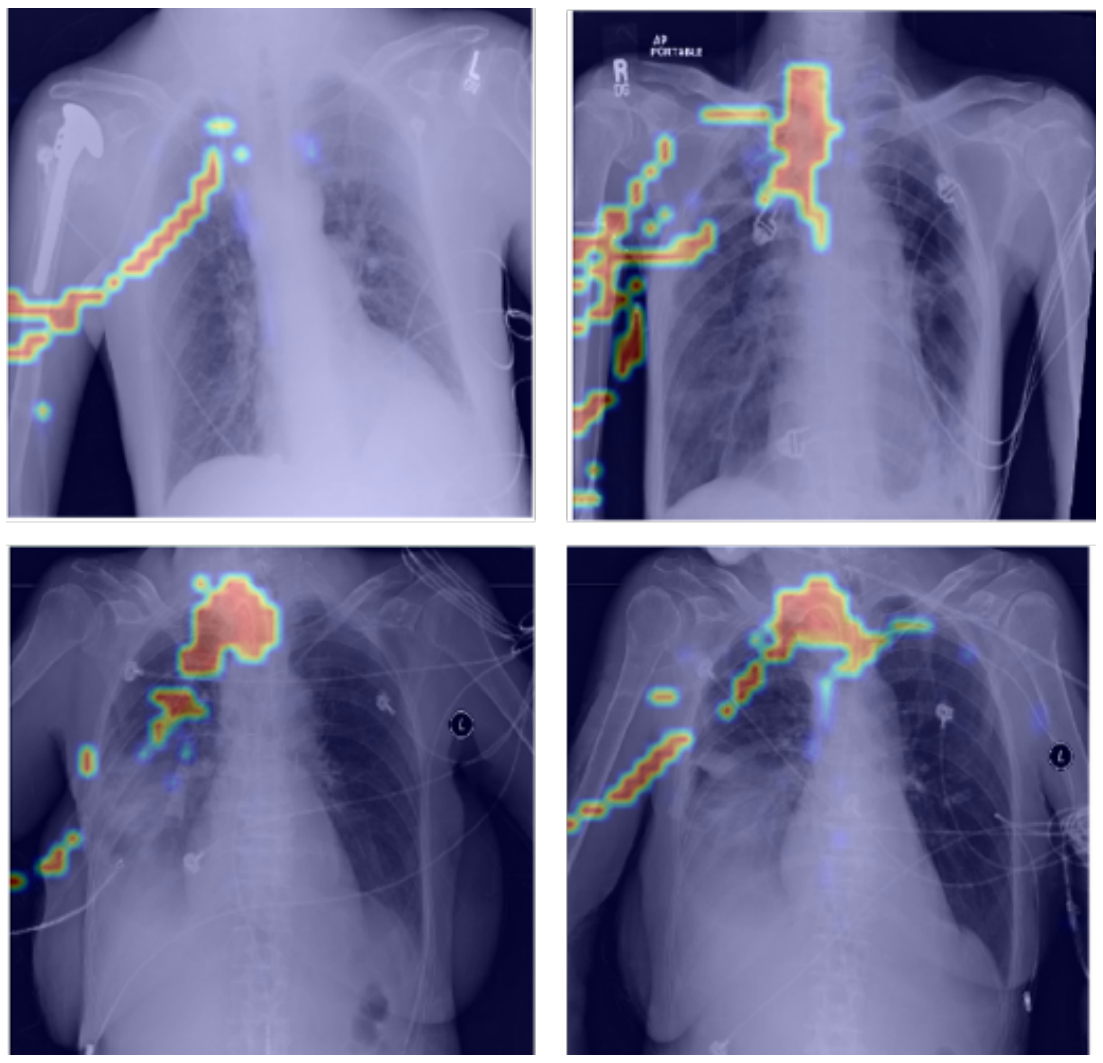

*(c) Concept-based explanation*

Figure 1: Approaches to model explainability for medical applications. (a) **Source attribution**: A large language model (LLM) generates a clinical response whose individual claims are attributed to specific passages in the provided medical guidelines using methods such as ContextCite[3]. (b) **Feature-based explanation**: Schematic representing the marginal effect of two features, asthma status and age, on a pneumonia mortality risk model developed by Caruana et al. [4]. (c) **Concept-based explanation**: Colored overlays highlight regions in four chest radiographs that match a concept learned by a prototypical model trained to classify pneumonia. The chest-drain pattern illustrates a potential shortcut in the model’s pneumonia predictions. Reproduced from [5].

In this work, we define XAI functionally as the integration of two complementary processes:

- **Characterization:** The technical process of deriving idealized representations [6] that serve as simplified proxies for a model’s decision process or internal representations.

- **Communication:** The translation of this characterization into a representation that enables a specific stakeholder to develop an often partial but actionable understanding of the underlying model’s decision process or internal representations. This understanding aims to be sufficient to infer or reproduce selected aspects of the model’s behavior without performing full model inference [7].

Figure 1 illustrates these two processes. For an AI developer, characterization might determine how asthma status influences predicted pneumonia mortality risk, with this relationship subsequently communicated through the feature-effect plot in Figure 1b. For a clinician, the characterization might instead establish which clinical guideline passages contributed to generating individual statements in an AI-generated recommendation, with these attributions then communicated through the source-grounding representation shown in Figure 1a. We therefore use explainability throughout this work to encompass both the technical characterization of an AI system and the communication of that characterization to an intended stakeholder. Given the inconsistent distinction between interpretability and explainability across the literature, we do not impose a strict separation between the two. We regard explainability, however, as one component of the broader concept of transparency, which may additionally encompass disclosures concerning, for example, training data and computational resources [8].

Whether such explainability is required for the clinical deployment of AI remains an open question in the literature. Following London’s argument that rigorous empirical validation may be sufficient without requiring access to a model’s internal reasoning [9], a substantial body of work has examined the necessity, limitations, and potential value of XAI in literature reviews, theoretical analyses and ethical debates [10–16], as well as empirical case studies [17–20]. Medical AI is expanding beyond task-specific predictive models towards foundation models, large language models (LLMs), multimodal systems, and agentic AI. In this work, agentic AI refers to AI systems that perform multi-step tasks by selecting and executing actions, including calls to external tools, with intermediate outputs informing subsequent actions. This evolution is accompanied by an expanding XAI landscape, with new explanatory targets, methods, and associated challenges. However, the technical literature and the broader clinical and socio-technical discussions remain only partially integrated. Technical studies describe an increasingly heterogeneous range of methods while often associating them with broad benefits such as safety, trust, or adoption. Conversely, empirical studies, clinical discussions and regulatory authorities often assess explainability as a relatively uniform intervention, without fully accounting for the different forms of information, limitations, and validation requirements associated with individual approaches.

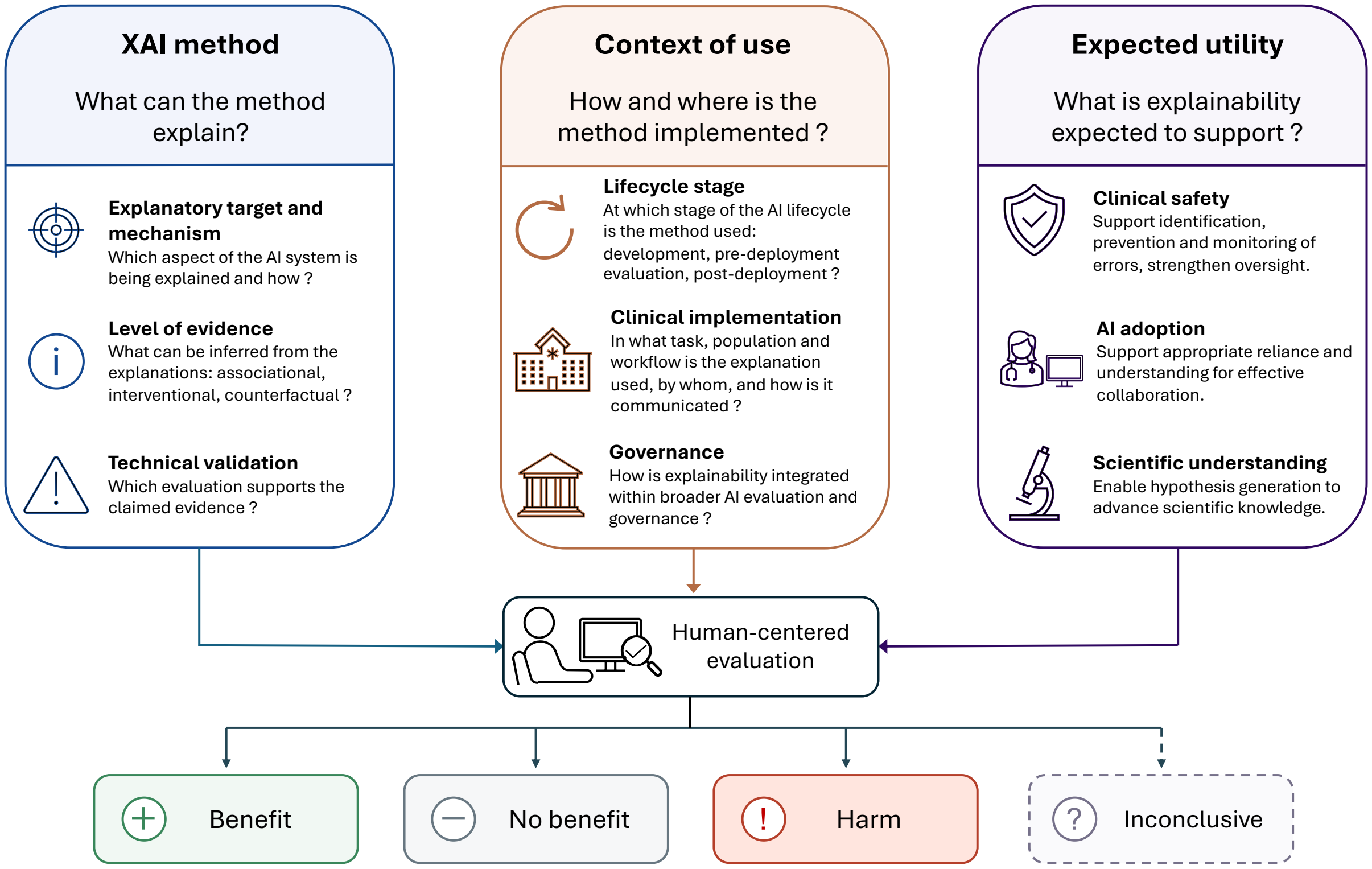

*Figure 2: Visual summary of the integrated perspective presented in this work, linking i) XAI methods, ii) their context of use, and iii) their expected utility. The figure highlights the key dimensions that jointly shape the value of an XAI approach and provides a structured view for situating explainability and its utility within the broader landscape of clinical AI.*

As summarized in Figure 2, our contribution is to bring these dimensions into an integrated view, connecting three elements that are often considered separately: i) the diversity of explainability methods and their explanatory targets along with the importance of technical evaluation; ii) their context of use; and iii) the expected utility. Our approach aligns the discussion around XAI in clinical settings with the growing effort to orient medical AI development and evaluation toward downstream clinical value, including by matching claims of value to appropriate evidence [21]. We examine this potential utility across three identified areas: clinical safety, human-centered and calibrated AI adoption, and scientific understanding.

For this Perspective, we draw on representative work on XAI methods and evaluation, clinical AI safety and governance, human–AI interaction, and the use of AI to support scientific inquiry. Literature was identified through author expertise and targeted searches, with contributions from all authors to reflect a broader view of the field. Examples were selected to illustrate distinct technical capabilities, limitations, validation requirements, and contexts of use. We aimed to reflect both supportive and conflicting findings, considering differences in study methods and contexts. The considered literature includes work published through August 2026.

# XAI methods and the evidence they support

Explainability of AI models is often framed as a binary distinction between fully transparent (white-box) and opaque (black-box) models. Within this view, explainability methods are typically seen as tools to convert black-box models into white-box ones. However, this framing fails to capture the complexity of the field. In reality, explainability operates along a continuum, offering insights at varying levels of abstraction and targeting distinct model components.

As illustrated in Figure 3, we categorize explainability methods according to their primary explanatory target and the mechanism used to generate the explanation, distinguishing five broad classes of explanation: white-box, semantic reasoning, outcome, internal/mechanistic, and language-based explanations. Each panel shows which part of the model is characterized and how that characterization is expressed. The figure also presents representative methods and illustrative medical applications. It further distinguishes between (i) intrinsic explainability, in which explanations form part of the model’s prediction process, either through explicitly interpretable architecture or through intermediate representations generated during inference, and (ii) post-hoc explainability, in which explanatory representations are constructed through additional analysis aimed at characterizing the model’s decision process or internal structure. Importantly, these categories are not intended to be mutually exclusive. Rather, the taxonomy is compositional, allowing individual approaches to span multiple classes by combining different explanatory targets or mechanisms. For example, Concept Relevance Propagation (CRP) combines the identification of internal concepts (internal explainability) with the propagation of their relevance to the input space (outcome) [22]. Although not discussed separately here, variants of most of these approaches are also applicable to graph neural networks [23–25].

## White-box

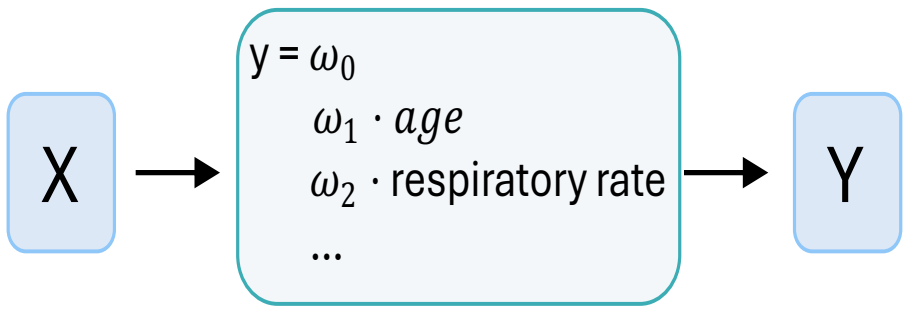

**Mechanism:** Models whose full decision mechanism can be explicitly inspected, traced, and verified without surrogate approximations.

**Methods :** Optimized Scoring Systems [26]; Explainable Boosting Machines [27]; Symbolified Kolmogorov-Arnold Networks (KANs) [28].

**Medical applications :** Seizure prediction [26] and pneumonia mortality risk prediction [4].

## Semantic reasoning

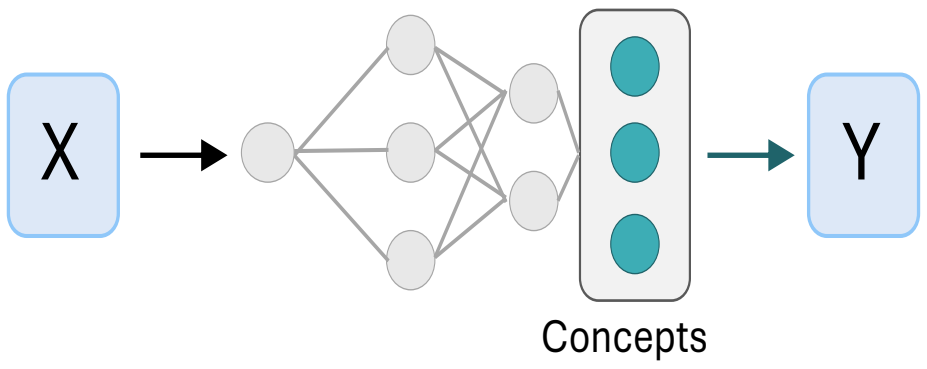

**Mechanism:** Architecture which form predictions as a combination of intermediate semantic concepts which can be visualized or described in the input space.

**Methods :** Concept-bottleneck models (CBMs) [29]; Prototypical models [30].

**Medical applications :** Prototype learning in pathology for cancer subtyping [31]; Semantics augmented LLM [32].

## Outcome

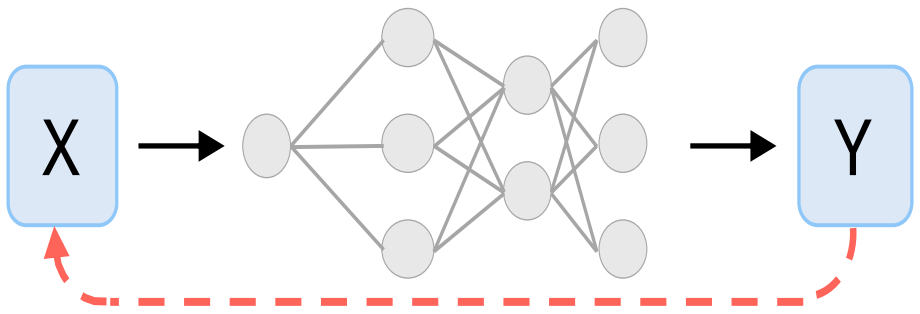

**Mechanism:** Identifies influential input features, counterfactual or training data point for a specific prediction [33,34].

**Methods :** SHAP [35]; LIME [36]; Grad-CAM [37]; LRP [38]; Influence functions [39]; ContextCite [3].

**Medical applications :** Pneumothorax [40] and COVID-19 [41] chest radiographs diagnosis.

## Internal / mechanistic

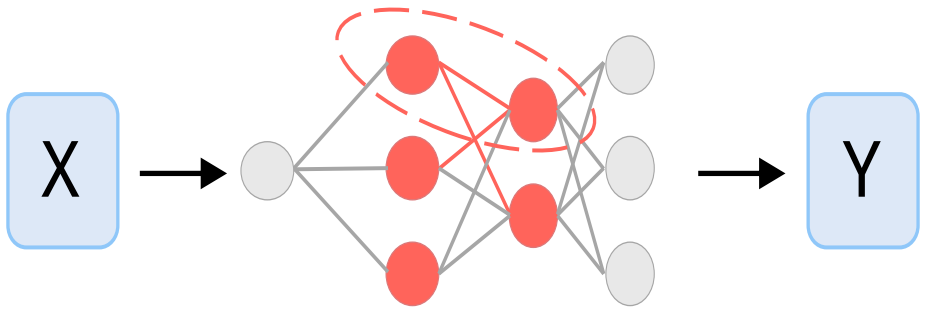

**Mechanism:** Analyzes internal structures (neurons, circuits) to understand how latent concepts (e.g., fairness) are encoded and potentially edit those concepts [42–44].

**Methods :** Network Dissection [45]; TCAV [46]; Probing [47]; Sparse autoencoders [48]; REPE [43].

**Medical applications :** Extracting biological concepts from pathology foundation models [49].

## Language-based

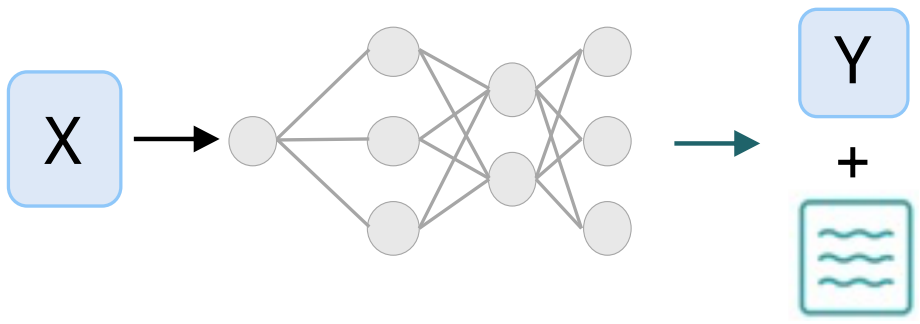

**Mechanism:** Generates natural-language rationales as part of the model’s inference process.

**Methods :** Reasoning models [50]; Chain-of-thought (CoT)[51]

**Medical applications :** Evaluation of explanation factuality and fidelity to model reasoning process on medical tasks [52–54].

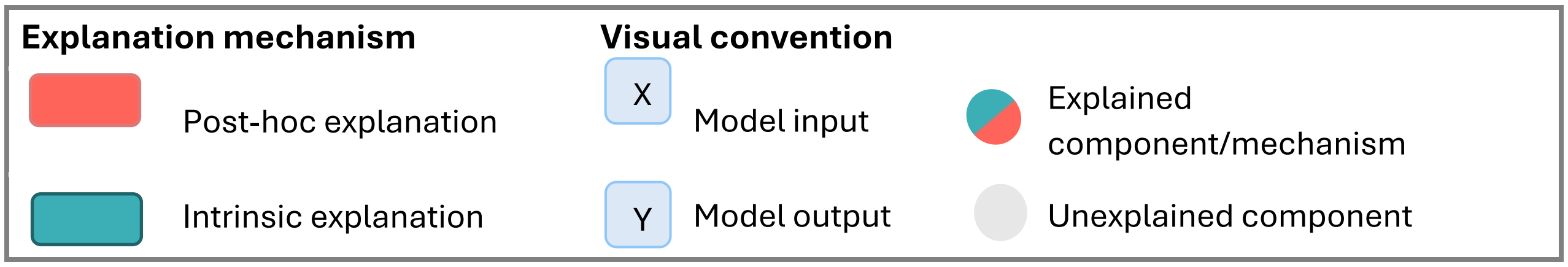

*Figure 3: Taxonomy of XAI methods according to explanatory target and explanation mechanism. Highlighted components indicate the primary model components or mechanisms characterized by each approach, whereas grey components remain unexplained.*

Beyond identifying which component of an AI system is being explained, it is also important to consider the level of evidence that an explanation can support. A useful distinction can be drawn from Pearl’s causal hierarchy, which separates associational, interventional, and counterfactual reasoning [55]. Applied to XAI, this distinction concerns evidence about what the explanation can reveal about the model itself. For example, successful concept probing may show that information about a concept can be decoded from a particular internal representation but does not establish whether, or to what extent, the model uses this information to produce its output. Supporting such a claim requires interventional evidence, for example by modifying or perturbing the relevant representation and demonstrating a corresponding change in downstream model behavior. Consequently, the intended explanatory claim determine the required level of evidence: associational evidence may support exploratory characterization or hypothesis generation, whereas an attribution claim identifying influential input features based on their impact on a model output requires interventional evidence.

*Table 1: Level of evidence supported by XAI methods based on Pearl’s causal hierarchy with a representative XAI example provided for each level.*

| Level of evidence | Evidence supported about the AI system | Example of XAI method |
| --- | --- | --- |
| **Associational** | Characterizes relationships observed between model inputs, internal representations, outputs, or other system components. | **Concept probing**: A probe shows that a concept can be decoded from an internal set of neurons and activations [47]. |
| **Interventional** | Establishes how model behavior changes when an input, representation, or component is modified. | **Representation intervention:** Identify and modify internal representations measuring the resulting change in model output (e.g hallucination) [56]. |
| **Counterfactual** | Determines what the model would have predicted under a specified hypothetical intervention, given the observed input and prediction. | **Counterfactual analysis**: Characterizes how a specified model intervention would have changed an observed generated response, using a structural causal model while preserving the inferred sampling-noise realization[57]. |

Importantly, explanatory claims are relative to the AI system being examined. Establishing a relationship within a model, at any level of the causal hierarchy, does not by itself establish a corresponding causal relationship in the underlying real-world process being modeled [58]. For example, an explanation of readmission model may relate higher predicted risk to patients with more frequent clinical visits. However, this would not establish that reducing actual visits would lower the patient’s risk of readmission.

# Revisiting Common Challenges of XAI Evaluation

Before the XAI methods described earlier can provide value in medicine, several challenges regarding how explanations are evaluated need to be carefully considered. Our functional definition of XAI as characterization and communication naturally leads to two interdependent levels of evaluation focusing on: i) the validity of the system characterization, and ii) the actionability of the communicated explanation within its intended socio-technical context.

**Validity of system characterization**

The first challenge concerns the validity of the characterization produced by an explainability method. In scientific practice, idealization, that is the deliberate simplification of complex phenomena, is often necessary for producing intelligible explanations [6,59]. Explainability methods aim to serve a similar function by providing simplified and necessarily partial representations of selected properties of an AI system. Approximation is therefore not inherently problematic; the key question is whether the characterization provides valid evidence for the claim being made about the model. Technical evaluation is therefore necessary to ensure that an explanation is not merely plausible to human evaluators [60].

A first requirement is faithfulness: the explanation should accurately reflect the model process or structure it aims to characterize. Furthermore, when an explanation claims to identify all contributions relevant to a prediction or behavior, completeness is additionally required [61]. Completeness concerns whether an explanation captures all contributions relevant to the model prediction or behavior it claims to explain, within an explicitly stated explanatory scope. Assessing completeness requires tests capable of detecting omitted contributions, including redundant or compensatory pathways. For example, Wang et al. compared the behavior of an identified circuit and the full model under corresponding component knockouts, revealing contributions not captured by the proposed circuit [62].

Beyond faithfulness and completeness, explanation validity may depend on additional properties such as consistency and robustness, as well as on whether evaluations of these properties are reproducible [61,63]. Current work in mechanistic interpretability similarly emphasizes the requirement for causal evaluation when claims about internal representations or computational mechanisms are intended to generalize [64]. The appropriate evaluation criteria therefore depend on both the explanatory target and the strength of the claim the characterization is intended to support, as summarized in Table 1.

Importantly, intrinsic explainability should not be equated with faithfulness [65]. Chain-of-thought (CoT) provides a particularly relevant example. CoT rationales are intrinsic in the sense that they are generated by the model itself during inference. This integration does not imply that the verbalized reasoning faithfully reflects the computations responsible for the final output. LLMs may produce plausible intermediate reasoning that diverges from, omits, or retrospectively rationalizes the processes that actually influenced their prediction [66,67]. This distinction is increasingly important for reasoning models and agentic systems, where natural-language traces may appear highly explainable while providing only limited evidence about the underlying computation.

**Contextual utility of communicated explanations**

The second challenge concerns whether a technically valid system characterization, once communicated, enables its intended stakeholder to develop useful understanding of a model’s components or decision process. Technical validity is a necessary prerequisite: human studies have shown that explanations can foster unwarranted trust when the underlying characterization is not technically valid [68,69]. Yet technical validity alone does not establish downstream utility. Determining whether an explanation actually supports its intended purpose therefore requires human-centered, application-grounded evaluation in the context in which it will be interpreted and used [70].

A substantial body of human-evaluation research has shown that the utility of explanations is not an intrinsic property of an XAI method, but emerges from the interaction between the explanatory representation, task, user, and context [19,68,71]. This applies even to white-box approaches. A scoring system with thousands of variables may expose individual contributions while remaining difficult to understand as a whole. For KANs, pruning and symbolification may similarly improve intelligibility by producing a more compact model that is itself used for prediction [28]. Different forms of explanation can consequently produce substantially different effects even when applied to the same decision task [72]. Human-centered evaluation should therefore assess not only whether an explanation provides benefit, but also which form of explanation best supports a particular purpose and stakeholder within a specific context.

Recent work has begun to operationalize this contextual evaluation. For example, CLIX-M proposes fourteen clinician-informed criteria for evaluating XAI in clinical decision-support systems [73]. This direction is consistent with broader clinical AI evaluation initiatives such as FUTURE-AI [74], which similarly emphasize evaluating AI systems in relation to their intended use, users, workflow, and deployment environment rather than through technical performance alone.

Technical and human-centered evaluations should therefore be considered complementary. Technical evaluation establishes whether an explanation provides valid evidence for the claim it makes about the model, including requirements such as faithfulness and completeness. Human-centered evaluation then determines whether that valid characterization, once communicated, produces the intended understanding or action within its target context. Importantly, such studies can also help establish which technical metrics provide meaningful proxies during the iterative development of XAI methods for downstream utility in a specific context.

# The Evolving Role of XAI in Medicine

Within the broader clinical ecosystem, this perspective highlights the utility of XAI across three critical dimensions: clinical safety, human-centered and calibrated adoption, and scientific understanding.

## Clinical Safety

Clinical safety evaluation spans the entire AI lifecycle, which can be broadly divided into two distinct phases: pre-deployment validation and post-deployment surveillance. A central challenge in pre-deployment validation lies in accurately assessing a model's underlying competence to ensure its generalization and clinical safety. There is a growing consensus that AI requires bespoke validation distinct from conventional interventions [77–81], yet the appropriate level and nature of evidence required remains an open question [77,82,83]. Currently, the prevalent strategy is to evaluate AI systems using “desideratum-focused” benchmarks that are frequently human-centric, such as medical licensing exams [84]. This rests on the assumption that high scores reflect human-like clinical capabilities. However, this assumption is misleading; models learn by minimizing mathematical proxies (e.g., next-token prediction), a process mechanistically distinct from human learning [85]. Consequently, high scores on human-centered benchmarks often mask a lack of robust competence, as starkly illustrated by the fragility of Multimodal Large Language Models (MLLMs) despite their high benchmark scores [52–54].

Because comparable performance between humans and models does not imply comparable underlying competence, current safety evaluations should be complemented with a “teleological” approach [84]. This approach focuses on characterizing a model's intrinsic properties to hypothesize potential failure modes. For instance, analyzing an LLM's training objective, data distribution, and architecture allowed researchers to hypothesize the model’s sensitivity to prompt formatting [84]. However, depending exclusively on human intuition to pinpoint these shortcomings falls short, as it is impossible to anticipate every error arising from non-human processing. This motivates explainability methods that can generate model-derived, testable hypotheses not only to investigate known risks, such as sensitivity to prompt formatting, but also previously unrecognized failure modes by characterizing the model’s learned relationships, decision patterns, and, where relevant, internal representations. For example, XAI enabled developers using a generalized additive model (GAM) to uncover a spurious association where the model had learned that asthma was associated with lower predicted pneumonia mortality risk [4]. This example illustrates how XAI can reveal unexpected model-specific associations learned from historical care patterns that may be difficult to anticipate from clinical knowledge alone.

## Post-deployment safety monitoring for LLMs and agentic AI

Beyond pre-deployment validation, post-deployment surveillance is crucial for ensuring the ongoing safety of AI models. As clinical AI expands beyond structured predictions, LLMs introduce a distinct set of challenges. A primary concern is the tendency of LLMs to “hallucinate”, that is generating responses that are plausible but factually incorrect [86]. These non-factual responses stem from intrinsic properties of the model's architecture and training processes [87,88] and persist despite mitigation strategies such as retrieval-augmented generation (RAG) [89]. In this context, recent advances in explainability can aid in verifying the provenance of generated facts.

In clinical summarization, source-attribution methods can help clinicians inspect which supplied passages contributed to generated statements [3,90]. Such contributions do not establish corroborative support: a model may misinterpret an influential passage. Evaluation should therefore distinguish attribution fidelity, assessed through controlled context ablations; source entailment, assessed by comparing each statement with the relevant passages; and clinical correctness, assessed against reliable clinical evidence and patient-specific information. Mechanistic explainability approaches can also inform targeted interventions leading for example to improved factual responses in comparisons on RAG benchmarks [56].

Beyond these specific uses of explainability, a fundamental challenge emerges from the increasing variability and context-dependence of modern AI systems, which weakens the assumption that pre-deployment validation can fully characterize stable input–output behavior throughout subsequent use. Three characteristics are particularly important in this regard. First, generative models such as LLMs rely on probabilistic generation and can therefore produce clinically different responses across repeated runs under otherwise identical conditions. Second, LLMs are highly steerable through in-context learning (ICL), such that their behavior can be substantially shaped by the prompt and surrounding context at inference time [91]. Third, agentic AI extends the relevant unit of analysis beyond individual model outputs to multi-step trajectories in which models may retrieve information, invoke external tools, or call additional AI models. Although these sequential capabilities can support complex tasks, they also introduce new vulnerabilities through the propagation and accumulation of errors across steps [92,93].

In such systems, explainability depends even more directly on observability and traceability. Execution logs that capture retrieved documents, intermediate plans, and tool calls with their arguments and outputs establish *what* occurred and provide the evidence needed to reconstruct an execution trajectory. Explainability goes further by characterizing *how* particular elements of that trajectory contributed to the resulting outcome. CoT may appear particularly suited to this purpose by exposing intermediate reasoning in natural language; however, as discussed above, it does not necessarily provide a faithful record of the computations underlying system behavior. This motivates the development and validation of explanation methods that operate over agent trajectories to identify which intermediate states or retrieved information were consequential for downstream outcomes. Recent work on failure attribution exemplifies this shift by moving beyond recording the events preceding a failure to identifying the specific components or steps that contributed to it [92,94]. Additional work seeks to ground generated reasoning in knowledge graphs, so that relations supporting an answer, for example, that a drug treats a particular condition or that an event is a complication of a treatment, can be inspected and verified, thereby helping explain why a specific response is provided [32].

A key requirement for AI safety is to move beyond performance assessment alone and establish a broader safety and risk profile that characterizes relevant failure modes and sources of risk [95]. Within this objective, explainability should be considered as one component of a broader safety framework. Before deployment, it can complement performance assessment, uncertainty quantification, and external validation by helping formulate and investigate potential failure modes [96]. After deployment, it can complement ongoing performance and drift monitoring by helping characterize changes in model behavior, alongside system-level observability and traceability mechanisms such as MedLog [97]. These complementary approaches should be embedded in translational evaluation and algorithmic auditing within a governance framework that spans the full AI lifecycle [79,98,99].

# Human-Centered and Calibrated AI Adoption

Clinical AI models, particularly clinical decision support systems (CDSS), are frequently justified solely by technical metrics like accuracy, assuming enhanced performance inherently translates to improved patient outcomes. However, because AI applications are usually embedded within human decision-making workflows, they must also be evaluated within their socio-technical context, specifically accounting for human-machine interactions [100–102]. From this perspective, the objective of explainability is not to maximize trust in AI, but to support appropriate reliance on its outputs.

Explanations can influence this reliance in both directions. On the one hand, explanations, including those provided by prototypical models, can reduce inappropriate under-reliance and facilitate more calibrated use of AI recommendations [17,103]. On the other hand, explanations may increase perceived understanding or confidence without improving a user's ability to determine whether the AI is correct, thereby promoting over-reliance and automation bias [104]. Particularly persuasive explanations, including natural-language rationales generated by large language models, may therefore become detrimental when users accept erroneous recommendations with insufficient scrutiny. The effect of XAI on reliance also appears to depend on AI literacy [104] and user expertise as recently illustrated in a study comparing lay participants and primary care physicians for dermatological diagnosis [105].

The consequences of over-reliance may also extend beyond individual decisions through AI-induced deskilling. Emerging evidence suggests that sustained use of AI assistance can affect clinicians’ unaided performance. In the ACCEPT trial, after three months of routine AI-assisted colonoscopy, adenoma detection during unassisted examinations decreased by 6 percentage points[106]. Because explanations can modulate reliance on AI recommendations, they may consequently influence how such effects develop over time. There has been recent work suggesting the use of XAI to keep users engaged and preserve clinicians’ skills [107]. Future studies should therefore assess XAI not only on immediate decision performance, but also its effect on preservation and development of expertise over time.

Importantly, AI adoption must also consider patient engagement. Patient-centered care requires involving patients in medical decisions, particularly when multiple reasonable options exist [108]. Black-box models can hinder this process, as clinicians require at least a partial understanding of the AI’s decision process to communicate relevant and appropriate information to patients and thereby support shared decision-making. Lacking this communication undermines patient autonomy and reduces treatment adherence [11,109]. Patients benefit from both local and global explanations at different stages of decision-making [18], and outcome explainability methods, such as heatmaps, resemble the justifications clinicians naturally give for non-AI decisions [110]. Importantly, model uncertainty and the uncertainty inherent to the explanatory characterization itself could benefit care if communicated without conveying a false degree of certainty or generating unnecessary anxiety [111].

Taken together, these considerations position XAI not only as a technical characterization problem but also as a communication intervention. Once the validity of the underlying characterization has been established, its communication should be evaluated and adapted to the intended stakeholder, accounting for expertise, informational needs, and cognitive load [13,112–114] potentially through adaptive explanations personalized to the individual user [105]. This is important for preventing unwarranted confidence, preserving users’ ability to recognize and detect AI errors [115], and hence realize the potential of XAI in promoting calibrated reliance on AI systems.

# Scientific understanding

The transformative potential of AI in driving scientific discovery is now well established [116]; the next frontier is harnessing it not merely as an oracle for discovery, but as a tool to deepen scientific understanding. In this context, scientific understanding of a phenomenon refers to having an adequate explanation that enables at least partial reasoning about how the phenomenon behaves under different conditions and supports further inferences by connecting it to existing empirical and theoretical knowledge [7]. A recent deep-learning model trained on ECG data illustrates what this can look like [117]. The approach first isolated a previously unrecognized high-risk population for sudden cardiac death and then, paired with a generative model, acting as an outcome-based explanation, surfaced a visible waveform feature that motivated a preliminary mechanistic hypothesis. This progression mirrors the broader process of scientific inquiry: from identifying patterns that support a prediction, to proposing candidate mechanisms as testable hypotheses, and ultimately to establishing scientific understanding through empirical validation and integration with existing knowledge.

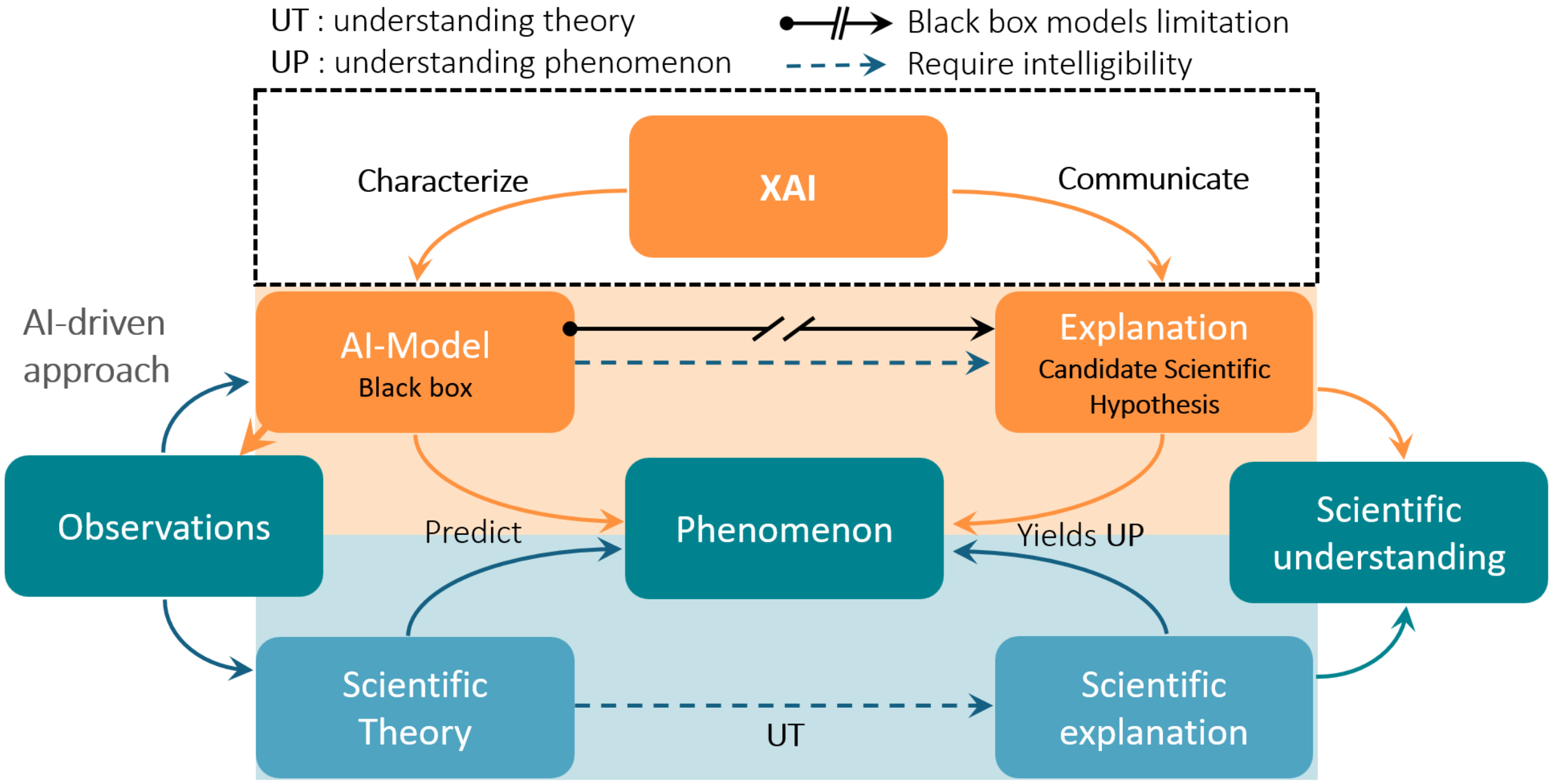

*Figure 4: Parallel between de Regt’s theory of scientific understanding [7] and the AI-driven approach for scientific understanding. UP stands for understanding phenomenon, while UT stands for understanding theory.*

To understand the value of XAI in scientific understanding, we can draw a parallel between the framework developed by de Regt for scientific theories [7] and an AI-driven approach, illustrating how an AI model can play a role similar to that of a scientific theory (see Figure 4). In this framework [7], achieving scientific understanding, defined as Understanding Phenomena (UP), requires possessing an adequate scientific explanation that connects a specific phenomenon to broader theoretical and empirical knowledge. Crucially, UP can only be achieved if the underlying theory, or in our case, the AI model, is intelligible, a state referred to as Understanding Theory (UT) and more formally characterized through the criterion for the intelligibility of theories (CIT) [7]. Intelligibility implies that the qualitative behaviors or outcomes of the model can be inferred without explicitly performing calculations. Consequently, explainability methods that render AI models intelligible are a prerequisite for scientific understanding (UP) when the model itself is meant to serve as the intelligible theory. This parallel also reflects the functional definition of explainability presented in the introduction as two complementary processes that are respectively: i) the process of making a model partially intelligible (UT), which serves as a prerequisite for ii) communicating explanations to a human. The second aspect requires that the explanation is tailored to the recipient’s existing knowledge in order to establish a meaningful connection between the explanation and the individual’s empirical and theoretical knowledge [118].

In practice, AI can contribute to scientific understanding in two distinct ways. First, even a fully opaque model can support scientific discovery by generating new observations or organizing existing data more efficiently than conventional approaches. This may occur through unsupervised clustering or phenotyping, or through predictive stratification that identifies patient populations for subsequent researcher-led investigation. In this setting, the AI system functions primarily as an observational instrument rather than as an intelligible theory; explainability is therefore not a prerequisite for its scientific value. Second, the model itself can become an object of scientific inquiry. When it captures patterns relevant to the phenomenon of interest, XAI can render aspects of the model’s representation of the phenomenon intelligible and thereby generate candidate hypotheses about the underlying phenomenon. The ECG model discussed above illustrates both roles. It first identified a previously unrecognized high-risk population, exemplifying the first role, for which explainability was not required. In a second step, XAI surfaced a specific waveform feature that motivated a candidate mechanism for sudden cardiac death. Through this second approach, XAI is beginning to contribute to hypothesis generation in biomedical research, including the identification of previously underappreciated prognostic markers in cancer [119].

Importantly, moving from an XAI-derived hypothesis to scientific understanding of the phenomenon requires a distinct process of empirical validation, through which model-derived candidate mechanisms are tested before they can contribute to the scientific understanding. When such findings are intended to inform clinical practice, they should then undergo the same validation and evidence-appraisal processes as other candidate clinical or biological findings, including assessment of clinical validity and utility, followed, where appropriate, by formal evidence-to-decision frameworks such as GRADE EtD [120].

# Conclusion

The value of explainability for integrating AI into clinical settings has long been debated. Rather than considering this value as intrinsic, we illustrate how it depends on the alignment between XAI methods and their technical capabilities, and the context in which that information is interpreted and used by the stakeholders. From this perspective, several priorities emerge for the development and evaluation of XAI in medicine.

**Match technical approaches to explanatory purposes.** Explainability should begin by defining what needs to be understood, by whom, and for what purpose within a specific task, workflow, and lifecycle stage. The explanatory claim should then determine the appropriate method and required validation.

**Integrate technical and human evaluation.** XAI should first be assessed using technical criteria to determine whether it validly characterizes the model property it claims to represent. After this step, human-centered evaluation is required to examine whether the explanation is understandable, contextually appropriate, and leads to useful and actionable insight for the intended stakeholders in real-world settings.

**Leverage explainability to establish model safety and risk profiles.** Integrate explainability within broader pre- and post-deployment safety and governance. XAI should complement performance assessment, observability, and traceability by helping characterize model competence and the conditions under which it succeeds or fails. While observability and traceability establish what occurred, explainability should help determine how and potentially why it occurred.

**Support appropriate reliance rather than greater trust.** Explanations can reduce under-reliance but can also promote automation bias, over-reliance, or unwarranted confidence. Their effect is therefore inherently context-dependent and should be evaluated with intended users in realistic workflows, including their impact on decision quality, error detection, and, if critical, the preservation or development of human expertise over time.

**Preserve scientific understanding alongside clinical utility.** As medical AI increasingly targets directly implementable clinical tasks, such as diagnosis, risk prediction, and clinical summarization, explainability offers a complementary opportunity to support scientific hypothesis generation and maintain the connection between applied AI and the development of medical knowledge.

Together, these principles shift the question from whether medical AI should be explainable to what needs to be explained, what evidence an explanation can legitimately support, and whether that understanding provides value in its intended context.

# Funding

HT and MB acknowledge financial support from the CERES foundation. MB is supported by a philanthropic donation from Mr. Nicolas Pictet and the Fondation privée des HUG. WS acknowledges support by the German Research Foundation (DFG) as research unit DeSBi [KI-FOR 5363] (459422098). G.M. acknowledges support from grant no. 22-4900-A0001-0: “Discipline-Informed Neural Networks for Interpretable Time-Series Discovery”. The funders had no role in the development or preparation of this manuscript.

# Competing interests

The authors declare no competing financial or non-financial interests.

# Author contributions

**H.T.** initiated the project and authored the initial draft with early feedback from **M.B.** The perspective was further refined by **W.S.** and **G.M.** through specialist XAI insights, while **P.E.** contributed clinical expertise and specific explainability methods. **C.L.** supervised the project and provided feedback throughout the manuscript’s preparation.